\documentclass{article}

\usepackage{microtype}
\usepackage{graphicx}
\usepackage{amsmath}
\usepackage{subfigure}
\usepackage{booktabs}
\usepackage{hyperref}

\usepackage[accepted]{mlsys2025}

\mlsystitlerunning{TASC: Sparse Attention for Video Diffusion}

\begin{document}

\twocolumn[
\mlsystitle{TASC: Sparse Attention for Video Diffusion with User-Specified Speedup Targets}

\mlsyssetsymbol{internship}{\textdagger}

\begin{mlsysauthorlist}
\mlsysauthor{Hossein Entezari Zarch}{usc,internship}
\mlsysauthor{Lingyi Liu}{netflix}
\mlsysauthor{Binh Tang}{netflix}
\mlsysauthor{Baolin Li}{netflix}
\mlsysauthor{Shaojing Li}{netflix}
\mlsysauthor{Murali Annavaram}{usc}
\end{mlsysauthorlist}

\mlsysaffiliation{usc}{University of Southern California}
\mlsysaffiliation{netflix}{Netflix}

\mlsyscorrespondingauthor{Hossein Entezari Zarch}{entezari@usc.edu}
\mlsyskeywords{Machine Learning, MLSys}

\vskip 0.3in

\begin{abstract}
Diffusion Transformers (DiTs) enable high-quality video generation but incur substantial computational costs due to quadratic spatiotemporal attention, particularly at high resolutions and long video durations. Existing sparse attention methods reduce these costs by selectively computing important attention interactions, but their sparsity parameters do not directly translate into predictable runtime speedups, and their budgeting policies may overlook substantial differences in attention characteristics across model components. We present \textbf{TASC}, a speedup-guided adaptive attention budgeting framework that translates user-specified speedup targets into attention computation budgets using a calibrated runtime model and dynamically adjusts sparsity through online calibration. TASC further exploits variations in attention concentration to distribute computation across groups of similar query tokens, allocating larger budgets to those with more concentrated attention distributions. Evaluations across Wan2.1, Wan2.2, and HunyuanVideo on text-to-video and image-to-video generation demonstrate that TASC consistently improves generation fidelity over existing sparse attention methods while requiring fewer exact attention computations, achieving up to 74.4$\times$ attention computation reduction. Across multiple models and resolutions, TASC achieves a mean absolute deviation of only 1.48\% from requested speedups and delivers up to 41$\times$ per-iteration speedup over dense attention for 4K video generation. The code will be released upon acceptance.
\end{abstract}
]

\begingroup
\renewcommand{\thefootnote}{}
\footnotetext{%
  \textsuperscript{1}\,University of Southern California.
  \textsuperscript{2}\,Netflix.
  \textsuperscript{\textdagger}\,Work done during an internship at Netflix.
  Correspondence: Hossein Entezari Zarch (\texttt{entezari@usc.edu}).%
}
\endgroup

\section{Introduction}
\label{Sec:Intro}

Diffusion Transformers (DiTs) have emerged as a powerful architecture for high-quality image and video generation~\citep{wan2025wan,kong2024hunyuanvideo,yang2025cogvideox}. However, their computational demands grow rapidly with increasing video resolution and duration, primarily due to the quadratic complexity of spatiotemporal self-attention~\citep{xi2025sparse,yang2026sparse,zhang2025spargeattention}. For instance, generating a five-second 4K video using Wan2.1-14B on a node with eight NVIDIA H200 GPUs can take over 3.5 hours, with attention accounting for more than 95\% of the runtime. Fortunately, attention distributions often exhibit substantial sparsity, with most attention mass concentrated on a small subset of tokens. This property has motivated training-free sparse attention methods that accelerate video generation by selectively computing important attention interactions.

Existing sparse attention methods typically follow a coarse-to-fine approach: tokens are grouped into blocks, their importance is estimated efficiently, and exact attention is computed only for selected block pairs. Recent methods, such as SVG2~\citep{yang2026sparse}, further improve this process by grouping similar query and key tokens into clusters. Each pair of query and key clusters forms an attention block, and the computation budget determines which blocks are evaluated exactly. SVG-EAR~\citep{zhou2026svg} builds upon this approach by prioritizing blocks with high estimated approximation error and compensating for the contributions of skipped blocks. Despite their effectiveness, these methods face two important limitations.

First, existing methods lack direct control over the computation required to achieve a desired runtime. Their sparsity is typically controlled through hyperparameters specifying the fraction of key clusters selected for exact attention. However, since cluster sizes vary, a fixed selection ratio does not necessarily translate into a fixed amount of computation. Moreover, reducing attention computation does not proportionally reduce runtime, as inference also involves non-attention operations and sparse attention overhead. Consequently, achieving a desired speedup requires tuning sparsity parameters, which may not generalize across video resolutions, sequence lengths, and hardware configurations.

Second, existing methods generally apply the same budget-control policy across attention layers, heads, and query clusters, despite substantial differences in their attention distributions. Such uniform allocation becomes particularly limiting under aggressive sparsity, where the available computation must be distributed carefully to preserve generation quality. Our analysis reveals considerable variation in attention concentration across heads and query clusters. More importantly, we observe that allocating more computation to heads with highly concentrated attention improves generation fidelity compared with uniform allocation under the same computation budget, particularly at high sparsity levels. These findings motivate allocating attention computation according to the characteristics of individual attention components rather than applying a uniform policy.

To address these limitations, we propose \textbf{TASC}, a speedup-guided adaptive attention budgeting framework built upon SVG-EAR for efficient video diffusion. TASC first translates a user-specified wall-clock speedup target into an attention computation budget using a lightweight runtime model. It then employs online calibration to determine the sparsity parameters required to meet this budget, using statistics collected during the preceding denoising iteration. To improve generation quality under limited computation, TASC further introduces concentration-aware budget allocation, assigning more computation to query clusters with concentrated attention distributions and less to those with diffuse distributions. The calibration mechanism accounts for this nonuniform allocation to approximately preserve the overall computation budget. By leveraging the similarity of attention statistics across adjacent denoising iterations, TASC performs these adjustments online without requiring additional dense attention passes.

We evaluate TASC on Wan2.1, Wan2.2, and HunyuanVideo across text-to-video and image-to-video generation tasks. Our results demonstrate that adaptive budgeting improves generation fidelity compared with uniform SVG-EAR while performing fewer exact attention computations. These improvements are particularly pronounced under aggressive sparsity, highlighting the importance of allocating limited attention computation where it is most beneficial.
Our main contributions are summarized as follows:
\begin{itemize}
\item We characterize the limitations of existing sparse attention budgeting, demonstrating that cluster-based sparsity parameters do not directly determine runtime and that attention concentration varies substantially across attention components.
\item We introduce a speedup-guided attention controller that translates runtime targets into computation budgets, with online calibration using previous-iteration statistics to dynamically adjust sparsity.
\item We propose concentration-aware budget allocation that redistributes computation across query clusters while preserving the overall attention computation budget, improving generation fidelity under aggressive sparsity.
\end{itemize}

\section{Background}
\label{Sec:Back}

\noindent\textbf{Diffusion Transformer-Based Video Generation.}
Modern video generation models, such as Wan~\citep{wan2025wan} and HunyuanVideo~\citep{kong2024hunyuanvideo}, employ Diffusion Transformers (DiTs)~\citep{peebles2023scalable} to iteratively denoise video representations in a compressed spatiotemporal latent space. During inference, generation starts from noisy video latents, which are partitioned into spatiotemporal patches and represented as a sequence of video tokens. At each denoising step, these tokens are processed by stacked Transformer blocks comprising multi-head attention and feed-forward networks (FFNs), conditioned on the denoising timestep and text prompt. Depending on the architecture, text conditioning is incorporated through separate cross-attention modules, as in Wan, or joint video-text attention, as in HunyuanVideo. Within each attention head, tokens are projected into queries, keys, and values. Full spatiotemporal attention allows each video query to attend to tokens across spatial locations and temporal frames, resulting in quadratic computational complexity with respect to the sequence length. Consequently, attention becomes a major inference bottleneck as video resolution and duration increase.

\noindent\textbf{Cluster-Based Sparse Attention.}
SVG2~\citep{yang2026sparse} accelerates spatiotemporal attention by clustering query and key tokens based on semantic similarity and reordering them into contiguous clusters. Consider an attention head with $N_q$ query tokens and $N_k$ key tokens, independently partitioned using $k$-means into $C_q$ query clusters $\{\mathcal{Q}_i\}_{i=1}^{C_q}$ and $C_k$ key clusters $\{\mathcal{K}_j\}_{j=1}^{C_k}$, respectively. Each query-key cluster pair $(i,j)$ forms an attention block of area $a_{ij}=|\mathcal{Q}_i||\mathcal{K}_j|$, proportional to its exact attention computation cost. To identify important blocks without computing full attention, SVG2 estimates their attention probabilities using cluster centroids:

\[
\hat{p}_{ij} =
\frac{|\mathcal{K}_j|\exp(\bar{q}_i\bar{k}_j^\top/\sqrt{d})}
{\sum_{u=1}^{C_k}|\mathcal{K}_u|\exp(\bar{q}_i\bar{k}_u^\top/\sqrt{d})},
\]

where $\bar{q}_i$ and $\bar{k}_j$ denote the query and key cluster centroids, respectively, and $d$ is the attention head dimension. The estimated probabilities provide an inexpensive measure of attention mass for prioritizing blocks for exact computation.

Building upon SVG2, SVG-EAR~\citep{zhou2026svg} introduces parameter-free linear compensation to approximate the contributions of skipped blocks using key and value cluster centroids. Since centroid-based compensation may be inaccurate for certain blocks, SVG-EAR employs Error-Aware Routing (EAR) to prioritize blocks with high estimated compensation error. Specifically, EAR estimates the error of each block $(i,j)$ by comparing the exact and centroid-approximated unnormalized attention contributions:

\[
\hat{E}_{ij} =
|\mathcal{Q}_i|
\sum_{t\in\mathcal{K}_j}
\left\|
e^{\bar{q}_i k_t^\top/\sqrt{d}}v_t
-
e^{\bar{q}_i\bar{k}_j^\top/\sqrt{d}}\bar{v}_j
\right\|_2^2,
\]

where $k_t$ and $v_t$ denote the key and value tokens, respectively, and $\bar{v}_j$ denotes the value centroid of cluster $\mathcal{K}_j$. EAR then ranks blocks by their error-to-cost ratio $\eta_{ij}=\hat{E}_{ij}/a_{ij}$, prioritizing blocks with higher scores for exact attention computation, while approximating the remaining blocks through linear compensation.

\label{Obs:BudgetControl}
\begin{figure}[t]
    \centering
    \includegraphics[width=\linewidth]{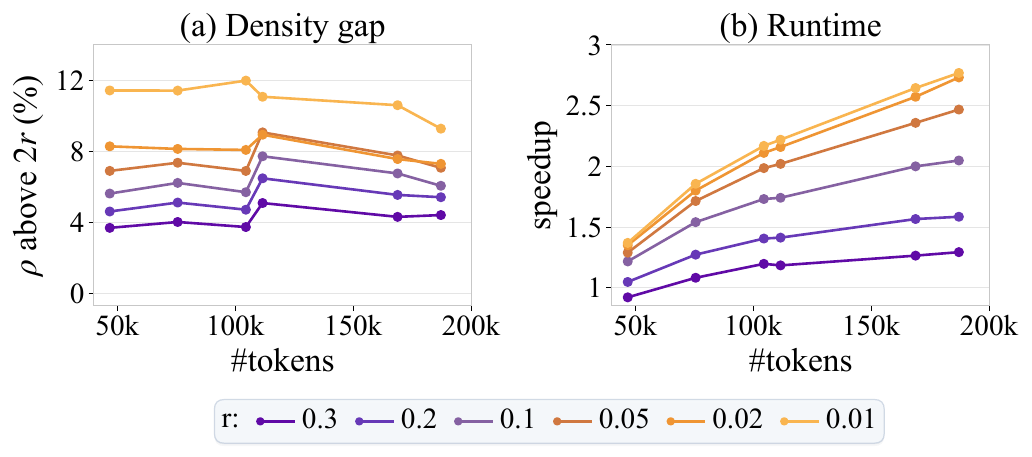}
    \caption{Impact of the minimum key-cluster ratio $r$ on (a) attention density deviation from $2r$ and (b) denoising-loop speedup across video sizes.}
    \label{fig:obs-budget-control}
\end{figure}

\noindent\textbf{Computation Budgeting in SVG-EAR.}
SVG-EAR controls exact attention computation through a minimum key-cluster ratio $r$. For each query cluster $\mathcal{Q}_i$, let $\pi_i$ denote the ordering of key clusters by decreasing estimated attention mass $\hat{p}_{ij}$. The computation budget is defined as the total area of the top $2rC_k$ key clusters:

\[
B_i = \sum_{j=1}^{2rC_k} a_{i,\pi_i(j)}.
\]

Within this budget, the top $rC_k$ key clusters are guaranteed exact attention computation, while the remaining budget is filled with additional blocks selected in descending order of their error-to-cost scores $\eta_{ij}$. Blocks not selected for exact computation are approximated through linear compensation. The resulting attention density, defined as the fraction of query-key token pairs computed exactly, is

\[
\rho =
\frac{\sum_{i=1}^{C_q}\sum_{j\in\mathcal{S}_i}a_{ij}}
{N_qN_k},
\]

where $\mathcal{S}_i$ denotes the key clusters selected for exact attention for query cluster $\mathcal{Q}_i$. Since cluster sizes vary, the same ratio $r$ can result in different attention densities across layers, heads, and denoising iterations. Moreover, SVG-EAR applies the same budget-control policy across attention components without explicitly accounting for differences in their importance.

\section{Motivations}
\label{Sec:Motiv}

\paragraph{Cluster budgets do not directly specify density or speedup.}
We examine how SVG-EAR's minimum key-cluster ratio $r$ affects attention density and runtime speedup. Using Wan2.1-I2V-14B on an NVIDIA H200, we vary $r$ across six video sizes, with sequence lengths ranging from 47K to 187K tokens. Figure~\ref{fig:obs-budget-control}(a) shows that the realized attention density $\rho$ consistently exceeds the nominal density $2r$ by 3.7--12.0\%, mainly due to variations in cluster sizes and block selection. Furthermore, Figure~\ref{fig:obs-budget-control}(b) shows that a fixed $r$ can yield substantially different runtime speedups across video resolutions and durations. For example, at $r=0.01$, the speedup ranges from $1.37\times$ to $2.77\times$ across the six video sizes. These observations show that $r$ does not determine attention density or wall-clock speedup, making it difficult to achieve a desired speedup.

\paragraph{Attention concentration can guide budget allocation.}
\label{Obs:ConcentrationAllocation}

\begin{figure}[t]
    \centering
    \includegraphics[width=\linewidth]{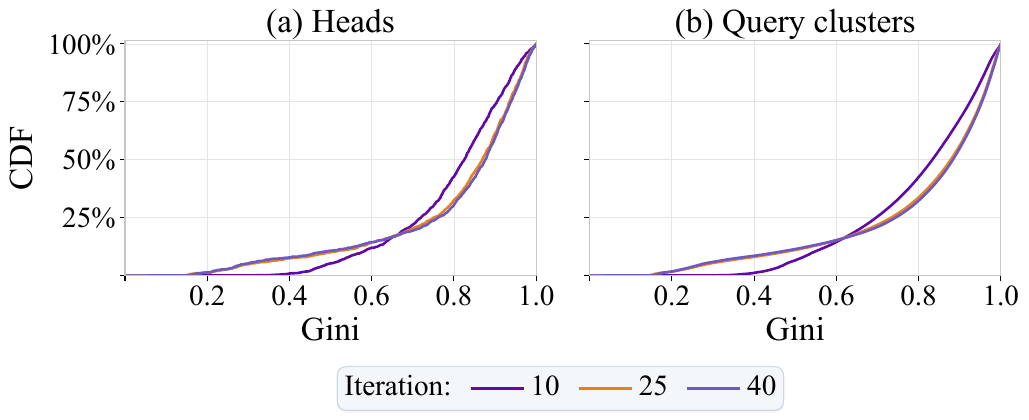}
    \caption{Distribution of attention concentration across (a) heads and (b) query clusters at different denoising iterations.}
    \label{fig:obs-concentration}
\end{figure}

We investigate whether attention concentration can guide the allocation of computation across attention components. We measure concentration using the Gini coefficient of each query cluster's estimated attention distribution $\hat{p}_{ij}$, where higher Gini indicates that attention is concentrated on fewer key clusters. For each head, we use the average Gini score of its query clusters. Figure~\ref{fig:obs-concentration} shows substantial variation in attention concentration across both heads and query clusters, raising the question of whether applying the same computation budget across attention components is optimal.

\begin{figure}[t]
    \centering
    \includegraphics[width=\linewidth]{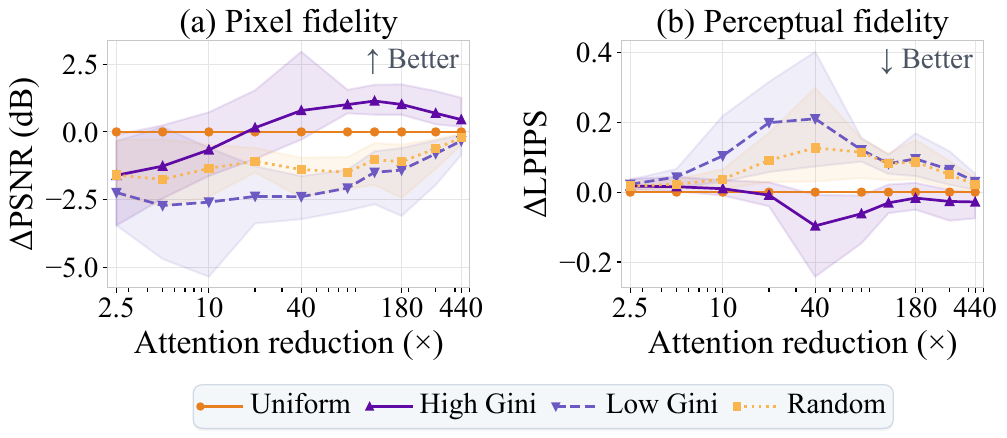}
    \caption{Impact of head-level budget allocation on (a) PSNR and (b) LPIPS relative to uniform SVG-EAR at matched attention density. Lines show mean changes; shading indicates variation across inputs.}
    \label{fig:obs-allocation-quality}
\end{figure}

To examine whether these differences can guide budget allocation, we conduct an experiment on ten video generation inputs. We divide attention heads into two groups, assigning one a larger computation budget and the other a smaller one. We compare three strategies that assign the larger budget to the highest-Gini heads, the lowest-Gini heads, or randomly selected heads, using rankings obtained from separate dense runs. Figure~\ref{fig:obs-allocation-quality} compares these strategies with uniform SVG-EAR at matched attention density. At high attention-reduction ratios, allocating more computation to high-Gini heads improves generation fidelity, while favoring low-Gini or random heads generally performs worse. At lower reduction ratios, however, high-Gini allocation does not consistently improve quality. These results motivate using attention concentration to allocate computation more effectively under aggressive sparsity.

\paragraph{Attention statistics are stable across adjacent iterations.}
\label{Obs:TemporalStability}

\begin{figure}[t]
    \centering
    \includegraphics[width=\linewidth]{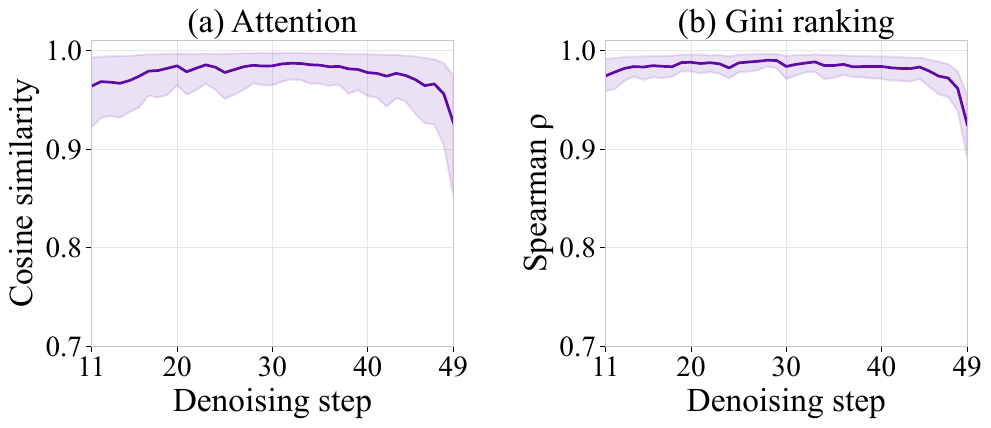}
    \caption{Similarity of attention statistics across adjacent denoising iterations: (a) cosine similarity of attention distributions and (b) Spearman correlation of query-token Gini rankings. Lines show medians and shading indicates interquartile ranges.}
    \label{fig:obs-temporal-stability}
\end{figure}

Online budget allocation requires model-wide attention statistics, which are unavailable before the current denoising iteration completes. We therefore investigate whether statistics from the preceding iteration can be used instead. Figure~\ref{fig:obs-temporal-stability} shows that attention distributions and Gini rankings remain highly similar across adjacent iterations, with median cosine similarity of 0.979 and Spearman rank correlation of 0.984, respectively. These observations motivate reusing the previous iteration's statistics to guide budget allocation in the current iteration, avoiding additional computation to collect model-wide statistics in advance.

\section{TASC}
\label{Sec:Method}

\begin{figure*}[t]
    \centering
    \includegraphics[width=\textwidth]{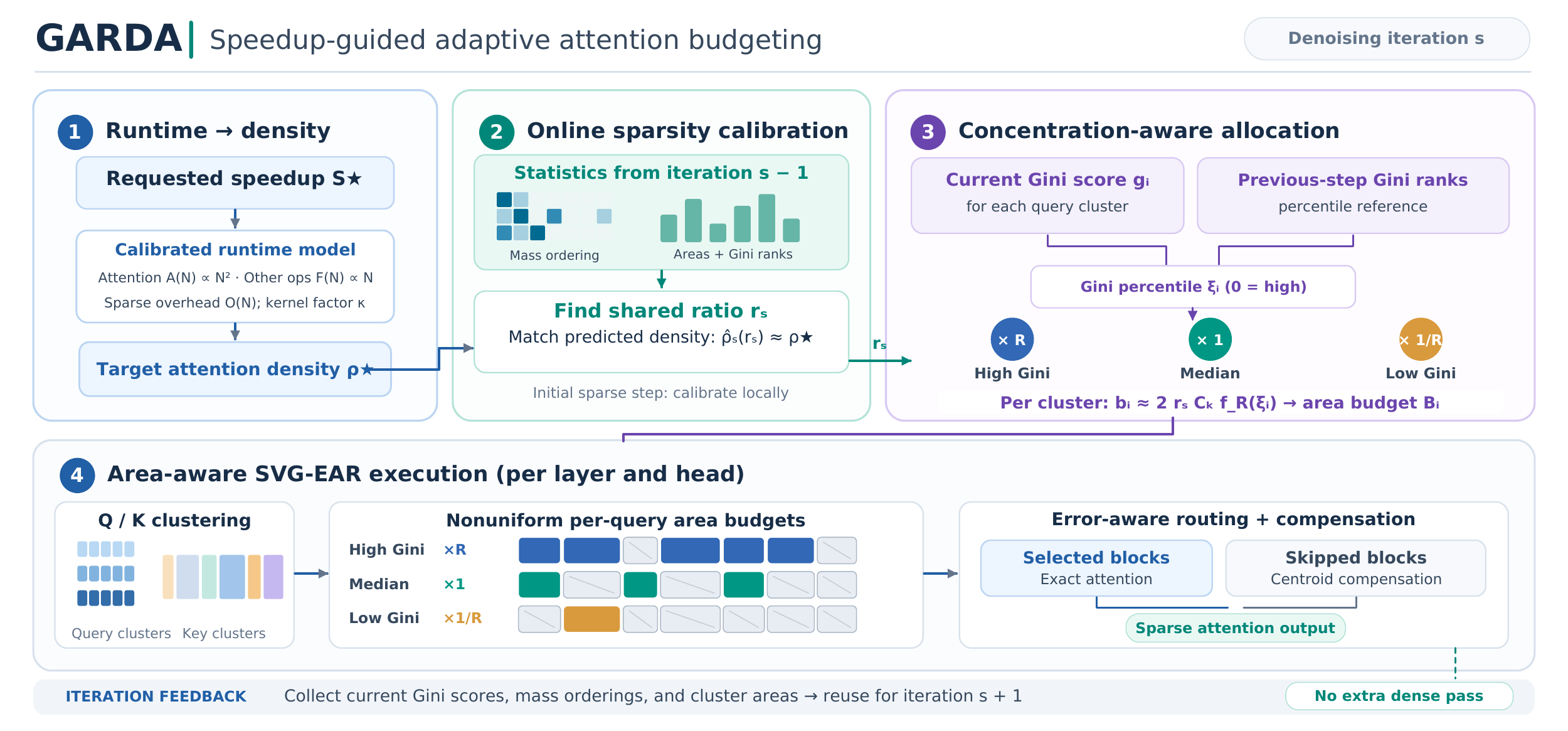}
    \caption{Overview of TASC. A calibrated runtime model converts a user-specified speedup target into an attention-density budget. TASC then uses statistics from the preceding denoising iteration to calibrate a shared sparsity ratio. Query-cluster budgets are adjusted according to attention concentration, assigning more computation to highly concentrated clusters. Finally, SVG-EAR performs exact attention on selected blocks and applies centroid-based compensation to skipped blocks. Current-iteration statistics are collected for subsequent calibration.}
    \label{fig:TASC}
\end{figure*}

Building on the motivating observations in Section~\ref{Sec:Motiv}, we introduce \textbf{TASC}, a speedup-guided adaptive attention budgeting framework that controls both the amount and distribution of attention computation during video diffusion. As illustrated in Figure~\ref{fig:TASC}, TASC consists of three main components. First, a calibrated runtime model translates a user-specified speedup target into a target attention density. Second, Gini-aware budget allocation distributes computation across query clusters according to their attention concentration, prioritizing clusters with more concentrated attention distributions. Third, online calibration adjusts the sparsity parameters using statistics from the preceding denoising iteration to maintain the target attention density despite variations in cluster sizes and budget allocation. TASC builds upon SVG-EAR, retaining its error-aware block selection and centroid-based compensation while enabling predictable speedup control and adaptive computation allocation.

\subsection{Speedup-Guided Density Control}
\label{Sec}

TASC translates a user-specified denoising-loop speedup $S^\star$ into a target attention density $\rho^\star$. As observed in Section~\ref{Obs:BudgetControl}, reducing attention computation does not proportionally reduce runtime due to dense warm-up iterations (initial full-attention steps critical for generation quality), non-attention computation, and sparsification overhead. We account for these costs using a lightweight runtime model calibrated offline for each model family and hardware configuration.

\noindent\textbf{Runtime Modeling.}
Let $N$ denote the number of video tokens. We approximate the dense attention time $A$, non-attention time $F$, and sparsification overhead $O$ per denoising iteration as
$$
A(N)=\alpha N^2,\qquad
F(N)=\beta N,\qquad
O(N)=\omega_0+\omega_1N
$$
These terms capture the quadratic cost of attention, the approximately linear cost of other model operations, and the overhead of sparsification operations such as clustering, block selection, and compensation. All times include the classifier-free guidance passes. For a given $N$, we model dense and sparse iteration times as
$$
T_{\mathrm{dense}}=A+F,\qquad
T_{\mathrm{sparse}}(\rho)=F+O+\kappa A\rho,
$$
where $\kappa$ accounts for differences in computational efficiency between sparse and dense attention kernels.

\noindent\textbf{Offline Calibration.}
We fit the runtime model using dense and sparse reference runs across different video token counts and attention densities. The measurements determine the coefficients for attention computation, non-attention computation, sparsification overhead, and sparse kernel efficiency. We also account for a one-time initialization cost $C$ in the first sparse iteration, where initial $k$-means clustering requires more iterations than subsequent steps that reuse cached centroids, along with kernel setup costs. The calibrated parameters are reused across inputs for the same model family and hardware configuration.

\noindent\textbf{Speedup-to-Density Conversion.}
Consider a generation with $n$ denoising iterations, of which the first $W$ use dense attention. A target speedup $S^\star$ corresponds to a total runtime budget 
$$T_{\mathrm{budget}}=nT_{\mathrm{dense}}/S^\star$$.
After subtracting the dense warm-up and initialization costs, we distribute the remaining time budget across the $n-W$ sparse iterations. Solving the runtime model gives the required attention density:
\begin{equation}
\rho_{\mathrm{raw}}=
\frac{1}{\kappa A}
\left(
\frac{T_{\mathrm{budget}}-WT_{\mathrm{dense}}-C}{n-W}
-F-O
\right).
\label{Eq}
\end{equation}

\subsection{Gini-Aware Budget Allocation}
\label{Sec:GiniAllocation}

Given the target attention density $\rho^\star$, TASC allocates computation across query clusters based on their attention concentration. As observed in Section~\ref{Obs:ConcentrationAllocation}, allocating more computation to high-Gini attention heads improves generation fidelity under aggressive sparsity. Motivated by this observation, TASC extends concentration-aware allocation to individual query clusters, assigning larger budgets to clusters with concentrated attention and smaller budgets to those with diffuse attention.

\noindent\textbf{Attention Concentration.}
We measure the concentration of each query cluster's estimated attention distribution $\hat{p}_{ij}$ using the Gini coefficient, where higher values indicate that attention is concentrated on fewer key clusters. To determine each cluster's relative concentration, we sort the Gini scores across all query clusters in the model and assign percentile ranks. However, the current iteration's scores are not all available until it completes. Since attention statistics remain stable across adjacent iterations (Section~\ref{Obs:TemporalStability}), we instead use the sorted Gini scores from the previous iteration to determine the percentile rank $\xi_i$ of each current query cluster. We use descending ranks, so $\xi_i$ is near $0$ for highly concentrated attention and near $1$ for diffuse attention.

\noindent\textbf{Relative Budget Allocation.}
We assign each query cluster a budget multiplier based on its Gini percentile. The multipliers decrease linearly from $R$ for the highest-Gini clusters to $1$ at the median, and then to $1/R$ for the lowest-Gini clusters, where $R\geq1$ controls the allocation contrast. For example, setting $R=4$ gives multipliers of $4$, $1$, and $0.25$ at the highest, median, and lowest Gini ranks, respectively. Setting $R=1$ recovers uniform allocation.

\noindent\textbf{Area Budget Allocation.}
For each query cluster $i$, we scale the shared reference count $2rC_k$ by its multiplier $f_R(\xi_i)$, where $r$ is calibrated in Section~\ref{Sec:BudgetCalibration}. We then convert the resulting key-cluster count into an area budget:
\[
b_i \approx 2rC_k f_R(\xi_i),
\qquad
B_i=\sum_{j=1}^{b_i}a_{i,\pi_i(j)},
\]
where $\pi_i$ orders key clusters by estimated attention mass, and $a_{i,\pi_i(j)}$ denotes the corresponding attention block area. The reference count $b_i$ is rounded and bounded to the valid key-cluster range. SVG-EAR then uses this budget for error-aware block selection and centroid compensation. TASC therefore redistributes computation across query clusters while preserving the underlying sparse attention mechanism.

\subsection{Online Density-Preserving Calibration}
\label{Sec:BudgetCalibration}

The Gini-aware allocation determines how computation is distributed across query clusters, while a shared ratio $r$ controls the overall budget. To achieve the target density $\rho^\star$, TASC calibrates $r$ using attention statistics from the previous denoising iteration, motivated by their temporal stability (Section~\ref{Obs:TemporalStability}).

\noindent\textbf{Density Estimation.}
For a candidate ratio $r$, we estimate the resulting attention density by applying the Gini-aware allocation rule to the previous iteration's query clusters. For each cluster, we determine its budget multiplier from its Gini percentile and calculate the total area of the highest-attention-mass key clusters within its allocated budget. Summing these areas across all query clusters gives the predicted density:

\begin{equation}
\widehat{\rho}_s(r)=
\frac{
\displaystyle\sum_i\sum_{j=1}^{b_i(r)}
a_{i,\pi_i(j)}^{(s-1)}
}{
\displaystyle\sum_i\sum_{j=1}^{C_k}
a_{i,\pi_i(j)}^{(s-1)}
},
\label{Eq:PredictedDensity}
\end{equation}

where $b_i(r)$ is the allocated key-cluster count for query cluster $i$ under the candidate ratio $r$, including its Gini multiplier. We evaluate feasible values of $r$ and select the one whose predicted density is closest to $\rho^\star$ in relative terms.

\noindent\textbf{Online Calibration.}
At each denoising iteration $s$, TASC determines the shared ratio $r_s$ using the previous iteration's attention-mass orderings, block areas, and Gini statistics. Each attention call then computes its current Gini scores and applies the corresponding multipliers to allocate computation according to $r_s$. Meanwhile, we collect the current Gini distribution and cluster-area statistics for calibration in the next iteration.

For the first sparse iteration, when previous statistics are unavailable, calibration is performed independently within each attention call using its current statistics. 

\section{Experiments}
\label{Sec:Exps}

\begin{table*}[t]
\centering
\footnotesize
\setlength{\tabcolsep}{2.5pt}
\renewcommand{\arraystretch}{1.1}
\label{tab:main-results}
\begin{tabular}{l*{3}{ccccc}}
\toprule
& \multicolumn{5}{c}{Wan2.1-T2V-14B} & \multicolumn{5}{c}{Wan2.2-T2V-A14B} & \multicolumn{5}{c}{HunyuanVideo-T2V-13B} \\
\cmidrule(lr){2-6}\cmidrule(lr){7-11}\cmidrule(lr){12-16}
Method & PSNR$\uparrow$ & SSIM$\uparrow$ & LPIPS$\downarrow$ & VB$\uparrow$ & $1/\rho\uparrow$
       & PSNR$\uparrow$ & SSIM$\uparrow$ & LPIPS$\downarrow$ & VB$\uparrow$ & $1/\rho\uparrow$
       & PSNR$\uparrow$ & SSIM$\uparrow$ & LPIPS$\downarrow$ & VB$\uparrow$ & $1/\rho\uparrow$ \\
\midrule
Dense      & -- & -- & -- & 81.72 & $1\times$ & -- & -- & -- & 83.17 & $1\times$ & -- & -- & -- & 80.60 & $1\times$ \\
SVG        & 11.48 & 0.206 & 0.713 & 66.18 & $16.6\times^\dagger$ & 10.31 & 0.160 & 0.708 & 69.91 & $16.6\times^\dagger$ & 15.14 & 0.381 & 0.583 & 69.63 & $62.0\times$ \\
SVG2       & 15.13 & 0.412 & 0.540 & 67.95 & $59.1\times$ & 15.93 & 0.445 & 0.507 & 70.43 & $59.8\times$ & 22.00 & 0.665 & 0.395 & 73.14 & $56.6\times$ \\
SVOO       & 17.94 & 0.537 & 0.424 & 69.91 & $58.6\times$ & 15.06 & 0.408 & 0.517 & 72.27 & $56.0\times$ & 22.50 & 0.674 & 0.384 & 73.67 & $57.1\times$ \\
SpargeAttn & 15.36 & 0.427 & 0.537 & 66.34 & $62.3\times$ & 14.51 & 0.381 & 0.522 & 73.81 & $62.3\times$ & 21.31 & 0.664 & 0.339 & \textbf{76.75} & $60.0\times$ \\
SVG-EAR    & 20.27 & 0.551 & 0.406 & 73.44 & $60.3\times$ & 18.59 & 0.529 & 0.421 & 77.36 & $57.5\times$ & 23.61 & 0.722 & 0.348 & 73.55 & $60.7\times$ \\
\textbf{Ours} & \textbf{21.13} & \textbf{0.592} & \textbf{0.334} & \textbf{78.32} & $\mathbf{70.2\times}$ & \textbf{18.95} & \textbf{0.560} & \textbf{0.374} & \textbf{81.50} & $\mathbf{69.0\times}$
              & \textbf{23.67} & \textbf{0.737} & \textbf{0.318} & 75.17 & $\mathbf{72.2\times}$ \\
\midrule
& \multicolumn{5}{c}{Wan2.1-I2V-14B} & \multicolumn{5}{c}{Wan2.2-I2V-A14B} & \multicolumn{5}{c}{HunyuanVideo-I2V-13B} \\
\cmidrule(lr){2-6}\cmidrule(lr){7-11}\cmidrule(lr){12-16}
Dense      & -- & -- & -- & 81.73 & $1\times$ & -- & -- & -- & 81.62 & $1\times$ & -- & -- & -- & 80.08 & $1\times$ \\
SVG        & 11.61 & 0.204 & 0.724 & 55.24 & $16.6\times^\dagger$ & 11.37 & 0.205 & 0.734 & 53.85 & $16.6\times^\dagger$ & 10.31 & 0.151 & 0.767 & 54.06 & $62.5\times$ \\
SVG2       & 13.99 & 0.369 & 0.558 & 63.35 & $63.4\times$ & 16.96 & 0.484 & 0.440 & 69.90 & $64.2\times$ & 20.85 & 0.593 & 0.415 & 69.17 & $57.2\times$ \\
SVOO       & 13.50 & 0.361 & 0.544 & 64.05 & $59.5\times$ & 15.51 & 0.433 & 0.465 & 67.90 & $58.3\times$ & 21.42 & 0.608 & 0.393 & 71.12 & $53.7\times$ \\
SpargeAttn & 14.43 & 0.374 & 0.585 & 60.23 & $62.3\times$ & 18.35 & 0.521 & 0.430 & 70.45 & $62.3\times$ & 20.42 & 0.606 & 0.360 & \textbf{74.61} & $60.0\times$ \\
SVG-EAR    & 20.19 & 0.574 & 0.404 & 74.32 & $63.1\times$ & 20.84 & 0.604 & 0.380 & 72.94 & $62.0\times$ & 22.24 & 0.666 & 0.361 & 71.32 & $62.4\times$ \\
\textbf{Ours} & \textbf{20.80} & \textbf{0.630} & \textbf{0.328} & \textbf{78.82} & $\mathbf{72.7\times}$ & \textbf{21.84} & \textbf{0.662} & \textbf{0.306} & \textbf{78.11} & $\mathbf{72.4\times}$ & \textbf{22.41} & \textbf{0.685} & \textbf{0.325} & 74.36 & $\mathbf{74.4\times}$ \\
\bottomrule
\end{tabular}
\caption{Generation quality and attention computation reduction across text-to-video (T2V) and image-to-video (I2V) models at 720p resolution. PSNR, SSIM, and LPIPS measure fidelity relative to dense-attention outputs from each method's respective implementation, while VB denotes the VBench quality score ($\times100$). The attention reduction factor $1/\rho$ is computed over sparse denoising iterations, where $\rho$ is the fraction of query-key token pairs computed exactly. Results are averaged over 50 inputs per setting unless otherwise noted. $^\dagger$SVG retains attention to the first latent frame, limiting its maximum attention reduction on Wan.}
\end{table*}

\noindent\textbf{Models.}
We evaluate TASC on three families of open-source video diffusion models: Wan2.1-T2V/I2V-14B and Wan2.2-T2V/I2V-A14B~\cite{wan2025wan}, and HunyuanVideo-T2V/I2V-13B~\cite{kong2024hunyuanvideo}. All experiments are conducted on a single NVIDIA H200 GPU at $1280\times720$ (720p) resolution. Wan generates 81-frame videos, while HunyuanVideo generates 129-frame videos. After 3D-VAE encoding and tokenization, each latent frame contains $45\times80=3,600$ video tokens, resulting in 75,600 tokens across 21 latent frames for Wan and 118,800 tokens across 33 latent frames for HunyuanVideo. Following prior work~\cite{zhao2025real,li2024distrifusion,lyu2025fastercache,liu2025timestep}, we use the first 20\% of denoising iterations as \emph{dense warm-up steps}, retaining full attention during these steps to preserve generation quality.

\noindent\textbf{Metrics.}
We evaluate generation fidelity relative to full-attention outputs using Peak Signal-to-Noise Ratio (PSNR), Structural Similarity Index (SSIM), and Learned Perceptual Image Patch Similarity (LPIPS). We additionally use VBench~\cite{huang2024vbench} to assess perceptual video quality. Computational efficiency is measured by attention density $\rho$, defined as the fraction of query-key token pairs computed exactly, and its inverse $1/\rho$, representing attention computation reduction. We report wall-clock speedup as the ratio of dense to sparse denoising-loop execution time.

\noindent\textbf{Datasets.}
For text-to-video generation, we use the optimized prompts from the Penguin Benchmark provided by the VBench team. For image-to-video generation, we use VBench image-prompt pairs with enhanced prompts, cropping input images to a $16:9$ aspect ratio for 720p generation. We randomly select 50 samples from each task for evaluation.

\noindent\textbf{Baselines and Implementation.}
We compare TASC against representative sparse attention methods, including SVG-EAR~\cite{zhou2026svg}, SVG2~\cite{yang2026sparse}, SVG~\cite{xi2025sparse}, SVOO~\cite{luo2026attention}, and SpargeAttn~\cite{zhang2025spargeattention}. TASC is implemented on top of SVG-EAR, retaining its clustering, error-aware routing, and centroid compensation mechanisms while introducing speedup-guided density control and Gini-aware budget allocation at the query-cluster level.

\subsection{Quality Evaluation}
\label{Sec:QualEval}

\noindent\textbf{Comparison with Existing Methods.}
Table~\ref{tab:main-results} compares TASC with existing sparse attention methods across six video generation settings. TASC consistently achieves higher PSNR and SSIM and lower LPIPS than SVG-EAR, while computing fewer exact attention interactions. For example, on Wan2.1-T2V-14B, TASC improves PSNR from 20.27 to 21.13 and reduces LPIPS from 0.406 to 0.334, while increasing attention reduction from $60.3\times$ to $70.2\times$. Similar improvements are observed across the other models and tasks. TASC also achieves higher VBench quality scores than SVG-EAR across all evaluated settings. These results demonstrate that Gini-aware budgeting improves the trade-off between generation quality and attention computation.

\noindent\textbf{Higher-Resolution Evaluation.}
We further evaluate TASC at 1080p across three model--task
settings, comparing against SpargeAttn and SVG-EAR at approximately
$40\times$ attention computation reduction. As shown in
Table~\ref{tab:main-results-1080p-vertical}, TASC consistently
achieves higher PSNR and SSIM and lower LPIPS than SVG-EAR across
all three settings at comparable attention densities.
For example, on Wan2.1-I2V-14B, TASC improves SSIM from 0.667
to 0.713 and reduces LPIPS from 0.375 to 0.317.
Similar improvements are observed on Wan2.1-T2V and
HunyuanVideo-T2V. These results further demonstrate the
effectiveness of concentration-aware budgeting across video
resolutions and generation tasks.

\begin{table}[h]
\centering
\small
\setlength{\tabcolsep}{3.5pt}
\renewcommand{\arraystretch}{1.1}
\label{tab:main-results-1080p-vertical}
\begin{tabular}{lrrrrr}
\toprule
Method & PSNR $\uparrow$ & SSIM $\uparrow$ & LPIPS $\downarrow$ & Density & FLOPs \\
\midrule
\multicolumn{6}{l}{Wan2.1-I2V-14B, 1080p, 81 frames} \\
\midrule
SpargeAttn & 19.52 & 0.597 & 0.412 & 2.46\% & $40.6\times$ \\
SVG-EAR & 22.25 & 0.667 & 0.375 & 2.44\% & $41.0\times$ \\
\textbf{Ours} & \textbf{22.92} & \textbf{0.713} & \textbf{0.317} & 2.57\% & $38.9\times$ \\
\midrule
\multicolumn{6}{l}{Wan2.1-T2V-14B, 1080p, 81 frames} \\
\midrule
SpargeAttn & 15.74 & 0.440 & 0.549 & 2.46\% & $40.6\times$ \\
SVG-EAR & 22.62 & 0.640 & 0.366 & 2.50\% & $40.0\times$ \\
\textbf{Ours} & \textbf{23.21} & \textbf{0.671} & \textbf{0.312} & 2.58\% & $38.7\times$ \\
\midrule
\multicolumn{6}{l}{HunyuanVideo-T2V-13B, 1080p, 129 frames} \\
\midrule
SpargeAttn & 22.63 & \textbf{0.723} & \textbf{0.297} & 2.48\% & $40.3\times$ \\
SVG-EAR & 22.99 & 0.691 & 0.392 & 2.54\% & $39.4\times$ \\
\textbf{Ours} & \textbf{23.21} & 0.715 & 0.357 & 2.55\% & $39.2\times$ \\
\bottomrule
\end{tabular}
\caption{Generation fidelity and attention computation reduction
at 1080p ($1072\times1920$) across three video generation settings.
Methods are configured for approximately $40\times$ attention
reduction. PSNR, SSIM, and LPIPS measure fidelity relative to
dense-attention outputs from each method's respective implementation.
Density ($\rho$) is the fraction of attention computed exactly,
and $1/\rho$ denotes the corresponding attention computation
reduction over sparse denoising steps. Results are averaged over
10 inputs per setting.}
\end{table}

\begin{figure}
    \centering
    \includegraphics[width=\linewidth]{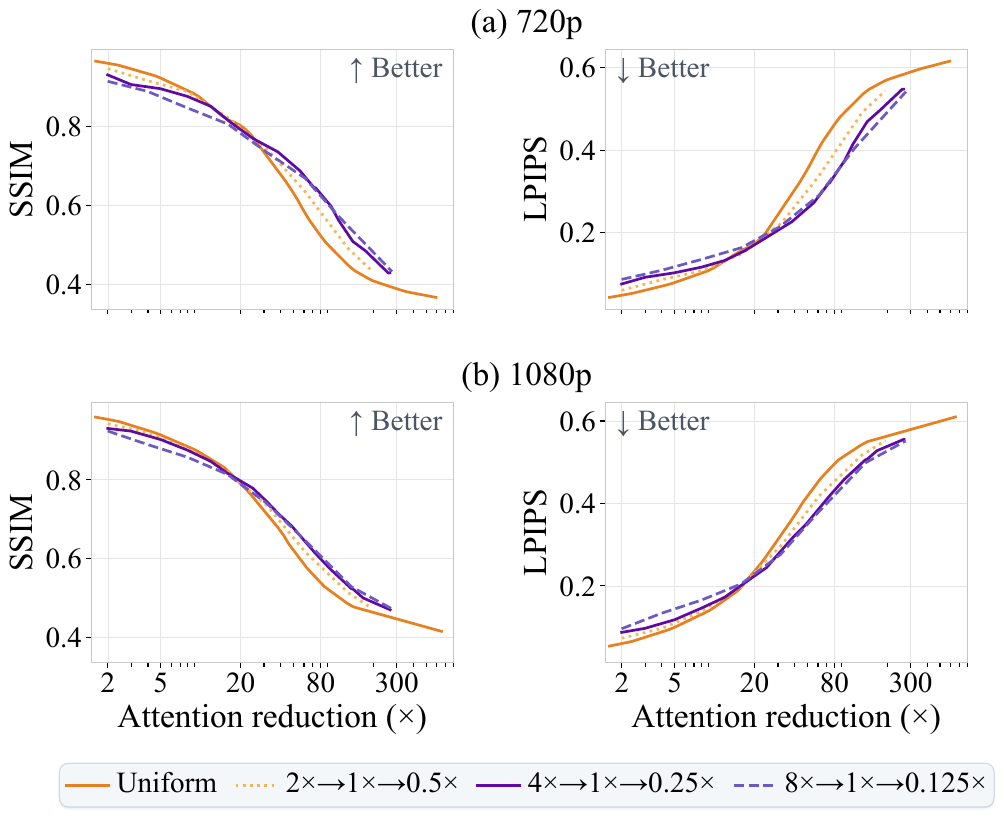}
    \caption{Effect of Gini-aware budget allocation on generation fidelity across attention-reduction ratios at two resolutions. The top row shows results at 720p and the bottom row at 1080p; the left column reports SSIM and the right column reports LPIPS. Different profiles vary the budget multipliers assigned from the highest- to lowest-Gini query clusters, compared with uniform allocation.}
    \label{fig:v4avr_profiles}
\end{figure}

\noindent\textbf{Impact of Budget Allocation.}
We further examine how the strength of Gini-aware allocation affects generation fidelity at 720p and 1080p. Figure~\ref{fig:v4avr_profiles} compares uniform allocation with three Gini-aware allocation profiles, using multipliers of $2\rightarrow1\rightarrow0.5$, $4\rightarrow1\rightarrow0.25$, and $8\rightarrow1\rightarrow0.125$ from the highest to lowest Gini ranks. At lower attention-reduction ratios, uniform allocation (SVG-EAR) generally achieves comparable or better fidelity. However, as attention becomes increasingly sparse, Gini-aware allocation preserves higher SSIM and lower LPIPS, with stronger allocation contrasts generally providing greater improvements. This trend is consistent across both resolutions, with the benefits of Gini-aware allocation emerging at lower attention-reduction ratios at 1080p. These results demonstrate that redistributing computation toward highly concentrated attention becomes increasingly beneficial under aggressive sparsity and generalizes across video resolutions.

\begin{figure}[h]
    \centering
    \includegraphics[width=\linewidth]{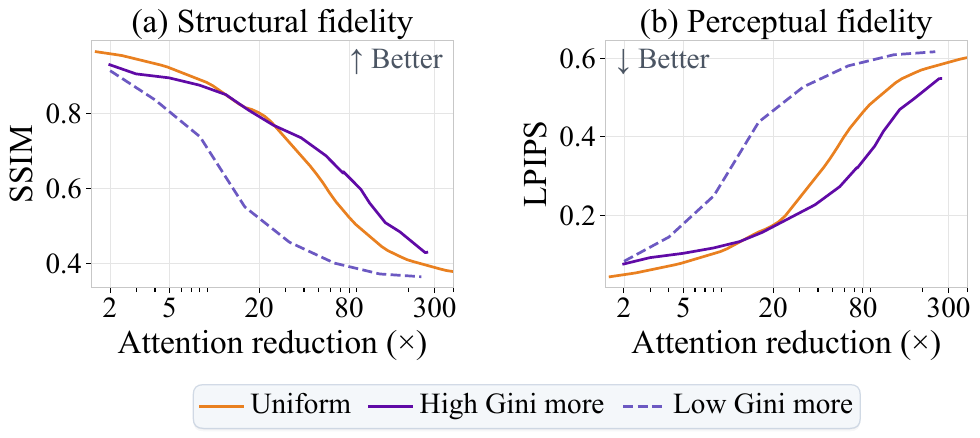}
    \caption{Effect of prioritizing high-Gini versus low-Gini query clusters on (a) SSIM and (b) LPIPS, compared with uniform SVG-EAR.}
    \label{fig:v4avr_ordering}
\end{figure}

\noindent\textbf{Impact of Allocation Direction.}
Figure~\ref{fig:v4avr_ordering} compares allocating more computation to high-Gini or low-Gini query clusters against uniform SVG-EAR. Under aggressive sparsity, prioritizing high-Gini clusters improves fidelity, while prioritizing low-Gini clusters significantly degrades it. This highlights the importance of allocating more computation to highly concentrated attention.

\subsection{Efficiency Evaluation}
\label{Sec:EffEval}

\begin{figure}[H]
    \centering
    \includegraphics[width=\linewidth]{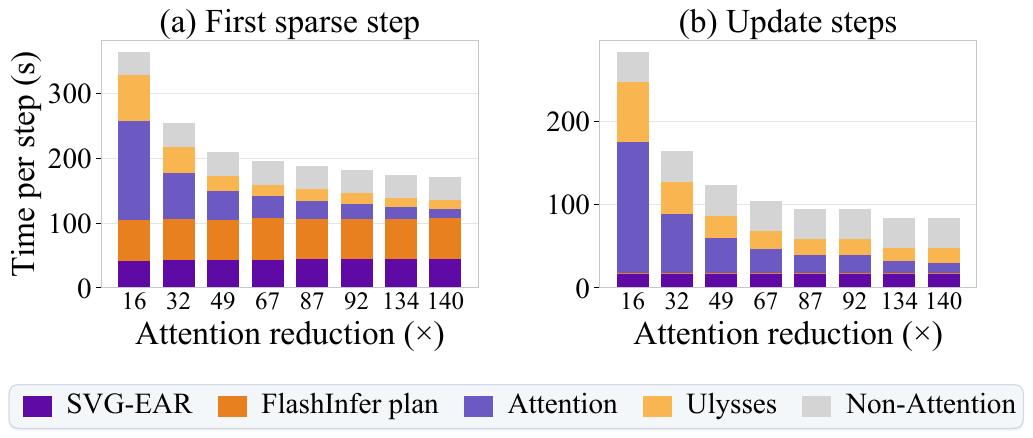}
    \caption{Per-iteration runtime breakdown of TASC on Wan2.1-T2V-14B at 4K resolution with 281 frames, using eight H200 GPUs. (a) First sparse iteration and (b) subsequent sparse iterations across realized attention-reduction ratios.}
    \label{fig:efficiency-breakdown}
\end{figure}

We evaluate TASC on Wan2.1-T2V-14B at 4K resolution with 281 frames (2.30 million video tokens) using eight NVIDIA H200 GPUs with Ulysses sequence parallelism. Figure~\ref{fig:efficiency-breakdown} presents the per-iteration runtime breakdown across different attention densities. Compared with the dense attention runtime of 3,468\,s per iteration, increasing attention reduction from $16\times$ to $140\times$ reduces the runtime of regular sparse iterations from 283\,s to 84\,s, achieving per-iteration speedups of $12.3\times$ to $41.3\times$. The first sparse iteration incurs additional initialization overhead from $k$-means clustering and kernel planning, resulting in higher runtime. These results demonstrate that the high-sparsity regime where TASC improves generation quality also delivers substantial wall-clock acceleration.

\begin{figure}[t]
    \centering
    \includegraphics[width=\linewidth]{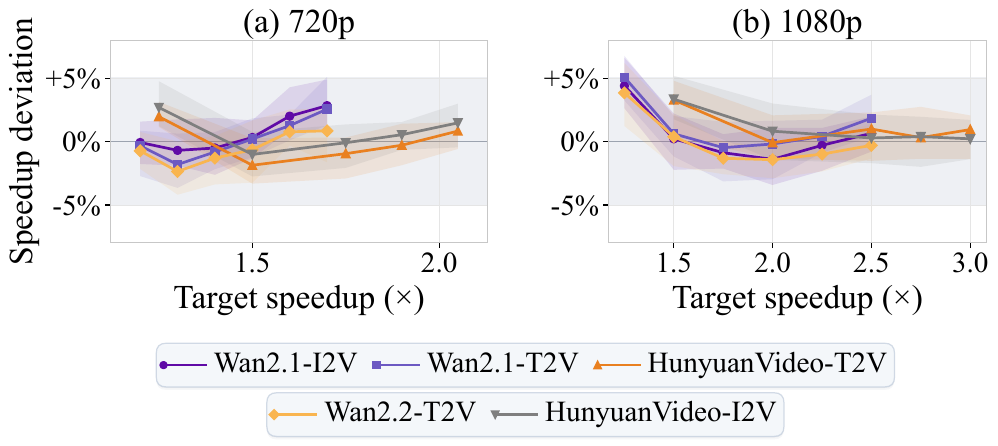}
    \caption{Deviation of achieved denoising-loop speedup from the target at (a) 720p and (b) 1080p. Lines show mean deviations, and colored bands indicate the minimum-maximum range across ten video inputs per target and model-task setting. The gray region marks $\pm5\%$ deviation. Positive values indicate achieved speedups above the target.}
    \label{fig:speedup-control-accuracy}
\end{figure}

\noindent\textbf{Speedup Control Accuracy.}
We evaluate TASC's ability to meet requested denoising-loop speedups across five model-task settings on a single H200 GPU. We sweep targets from $1.2\times$ to $2.05\times$ at 720p and from $1.25\times$ to $3.0\times$ at 1080p, evaluating ten video inputs per target and setting. We fit a single set of runtime coefficients for each model family (Wan and HunyuanVideo), using one calibration video per model at each resolution. These coefficients are then held fixed across all evaluated inputs and resolutions, including model variants excluded from calibration: Wan2.2-T2V uses the Wan coefficients, while HunyuanVideo-I2V uses those fitted for HunyuanVideo-T2V. Figure~\ref{fig:speedup-control-accuracy} reports relative speedup deviation, defined as $100(S_{\mathrm{achieved}}/S^\star-1)\%$, with denoising-loop times including dense warm-up and sparse initialization. The results demonstrate that TASC closely tracks requested speedups across different models, inputs, and resolutions, even when reusing runtime coefficients calibrated on a limited set of inputs and model variants.

\section{Related Work}
\label{Sec:RelatedWork}
\noindent\textbf{Structured Spatiotemporal Sparse Attention.}
A line of work accelerates video diffusion by exploiting spatial and temporal structure in attention. Sliding Tile Attention (STA)~\citep{zhang2025fast} restricts computation to hardware-efficient local spatiotemporal tiles, while Sparse VideoGen (SVG)~\citep{xi2025sparse} uses online profiling to distinguish spatial and temporal attention-head patterns. Radial Attention~\citep{li2026radial} employs distance-dependent sparse masks, and Compact Attention~\citep{li2025compact} combines adaptive tiling, temporally varying windows, and configuration search to capture heterogeneous patterns. Sparse-vDiT~\citep{chen2026sparse} uses hardware-aware offline search to select layer- and head-specific sparse strategies, whereas VORTA~\citep{sun2026vorta} routes attention computations among specialized sparse variants. For longer video sequences, LVSA~\citep{glorian2026lvsa} combines local windows with rotating global anchors, while DSA~\citep{li2026dsa} integrates sparse attention with distributed inference. These approaches exploit complementary sources of structural redundancy, but do not directly map a requested denoising-loop speedup to a controlled attention budget.

\noindent\textbf{Content-Adaptive Sparse Attention and Approximation.}
Other methods estimate important attention interactions from model activations. AdaSpa~\citep{xia2025training} combines head-adaptive block sparsity with online search informed by attention stability across denoising steps, while DraftAttention~\citep{shen2025draftattention} uses low-resolution attention estimates to guide full-resolution sparse computation. SpargeAttention~\citep{zhang2025spargeattention} applies two-stage online attention filtering, and XAttention~\citep{xu2025xattention} uses antidiagonal scores to estimate block importance. SVG2~\citep{yang2026sparse} clusters and reorders semantically similar query and key tokens for efficient block selection and supports dynamic top-$p$ budgeting. AdaCluster~\citep{tan2026adacluster} further adapts query--key clustering to their different similarity characteristics and heterogeneous layer-wise token distributions. DFSAttn~\citep{hu2026dfsattn} combines token reordering, hierarchical block scoring, and adaptive sparse-mask caching. Rather than simply discarding skipped interactions, SVG-EAR~\citep{zhou2026svg} approximates their contributions using cluster centroids and prioritizes exact computation through error-aware routing. TASC retains this underlying sparse attention mechanism while focusing on how its computation budget is controlled and distributed.

\noindent\textbf{Adaptive Sparsity and Runtime Budgeting.}
Prior work also adapts sparsity across attention components or denoising steps. SVOO~\citep{luo2026attention} uses offline layer-wise sensitivity profiling with online query--key co-clustering, and CalibAtt~\citep{yehezkel2026accelerating} calibrates reusable block-level sparsity patterns across inputs, layers, heads, and timesteps. RAPID~\citep{lin2026rapid} caches attention importance for reuse across denoising steps and combines top-$k$ and top-$p$ block selection; GSRS~\citep{dai2026sparse} progressively increases sparsity during denoising while narrowing subsequent block searches. VMoBA~\citep{wu2506vmoba} uses global and threshold-based block selection to accommodate nonuniform attention, while Twilight~\citep{lin2026twilight} studies adaptive top-$p$ attention pruning for long-context language models. Trainable alternatives, including VSA~\citep{zhang2026faster}, Veda~\citep{han2026veda}, and SpargeAttention2~\citep{zhang2026spargeattention2}, learn or distill sparse computation to preserve fidelity at high sparsity. Unlike methods that primarily adapt sparse patterns or selection thresholds, TASC converts a user-specified denoising-loop speedup into an attention-density target and calibrates its computation budget online, while reallocating computation across query clusters according to attention concentration.

\section{Conclusion}
\label{sec:conc}
We presented TASC, a speedup-guided adaptive attention budgeting framework for video diffusion. TASC translates user-specified speedup targets into attention budgets, dynamically calibrates sparsity, and improves generation fidelity through concentration-aware budget allocation. Evaluations across Wan2.1, Wan2.2, and HunyuanVideo demonstrate improved fidelity over SVG-EAR, with up to $74.4\times$ attention computation reduction. TASC also tracks requested speedups with only $1.48\%$ mean absolute deviation and achieves up to $41.3\times$ per-iteration speedup at 4K resolution, demonstrating both predictable runtime performance and improved generation quality.

\bibliography{example_paper}
\bibliographystyle{mlsys2025}

\section*{Appendix}
We show additional visual comparisons at 1080p across different attention budgets. Each figure compares frames generated by TASC, existing sparse attention methods, and dense attention. The labels report each method’s attention reduction and generation fidelity.

\begin{figure*}[t]
    \centering
    \includegraphics[width=\textwidth]{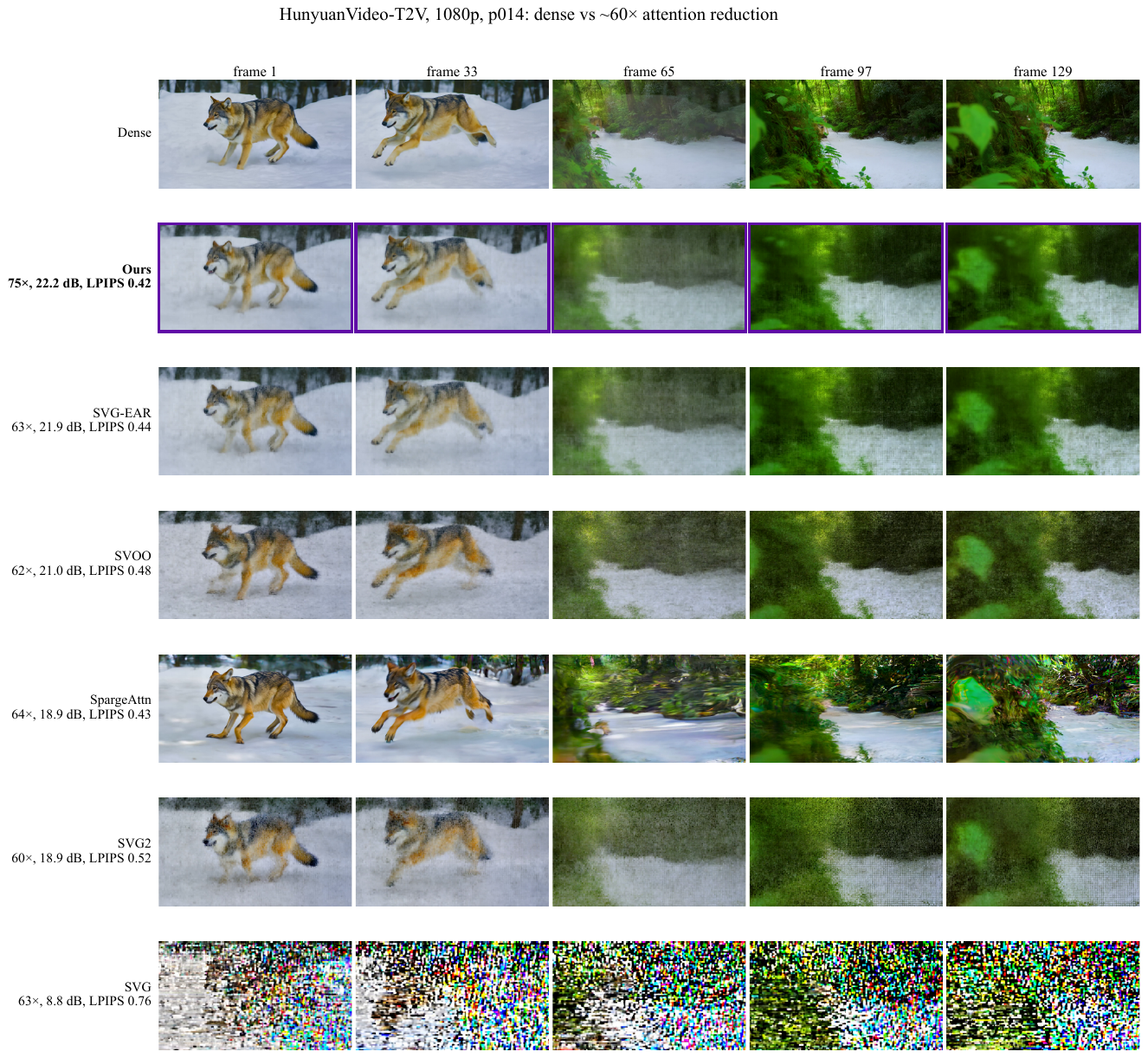}
    \caption{}
\end{figure*}

\begin{figure*}[t]
    \centering
    \includegraphics[width=\textwidth]{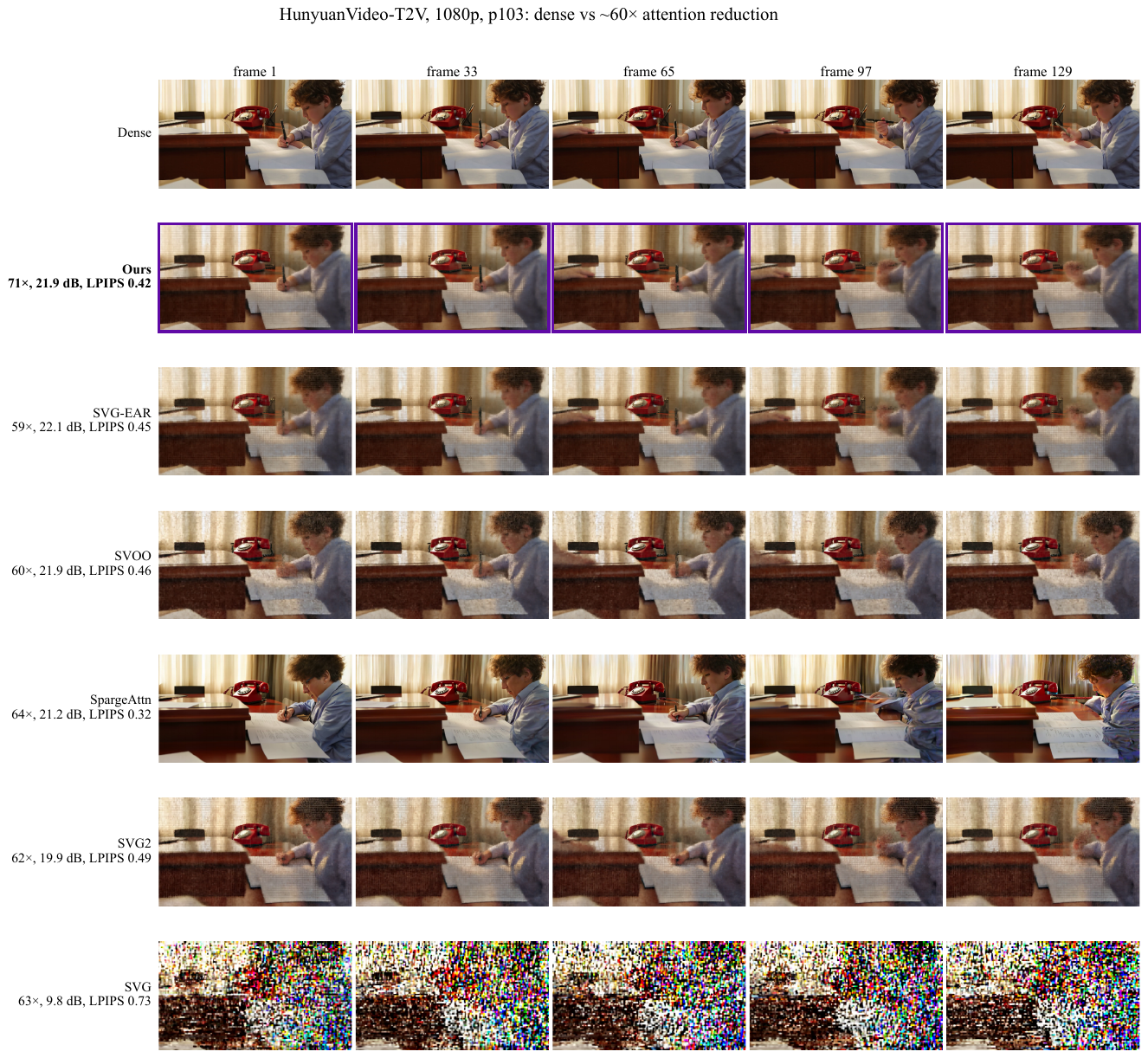}
    \caption{}
\end{figure*}

\begin{figure*}[t]
    \centering
    \includegraphics[width=\textwidth]{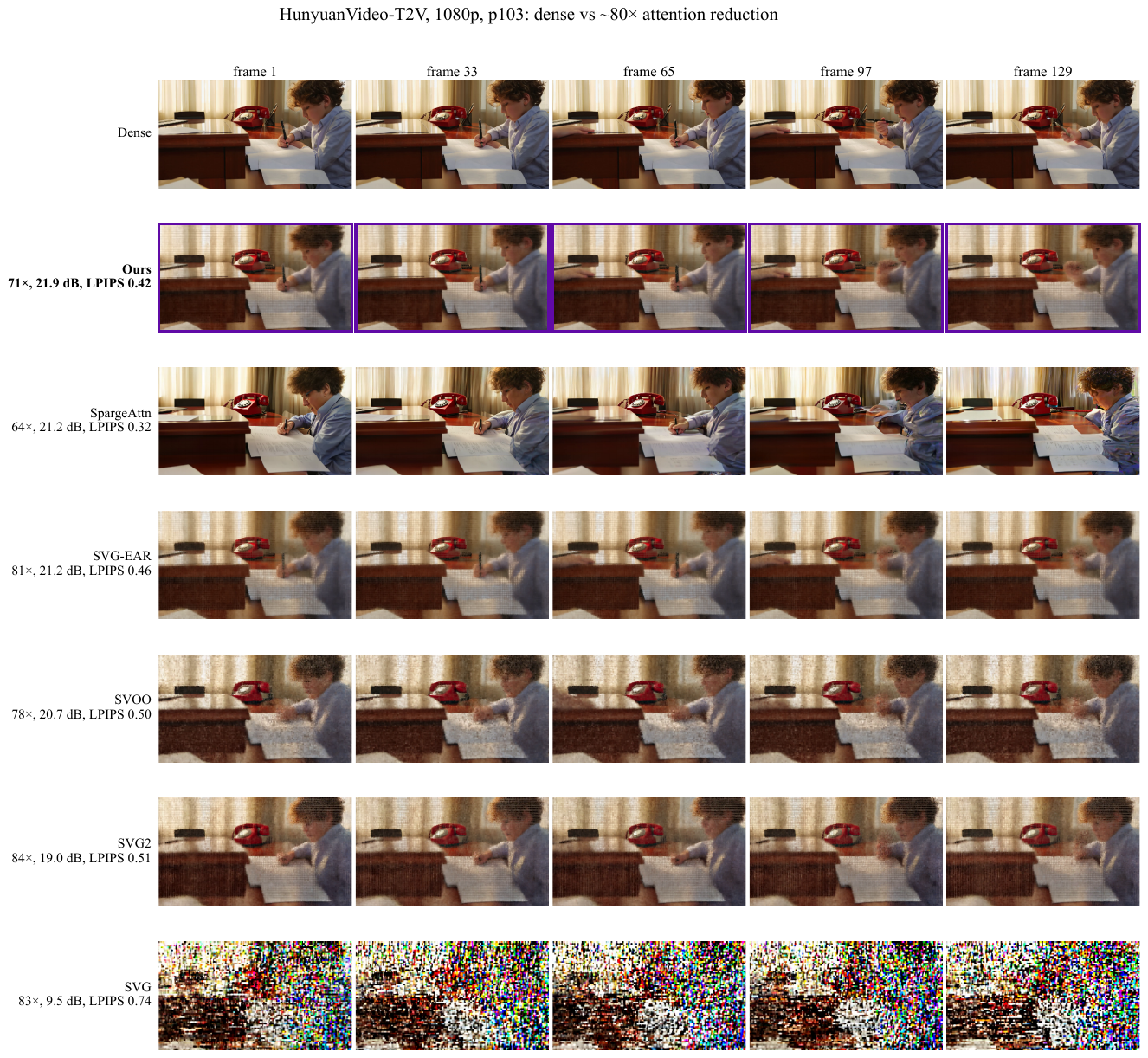}
    \caption{}
\end{figure*}

\begin{figure*}[t]
    \centering
    \includegraphics[width=\textwidth]{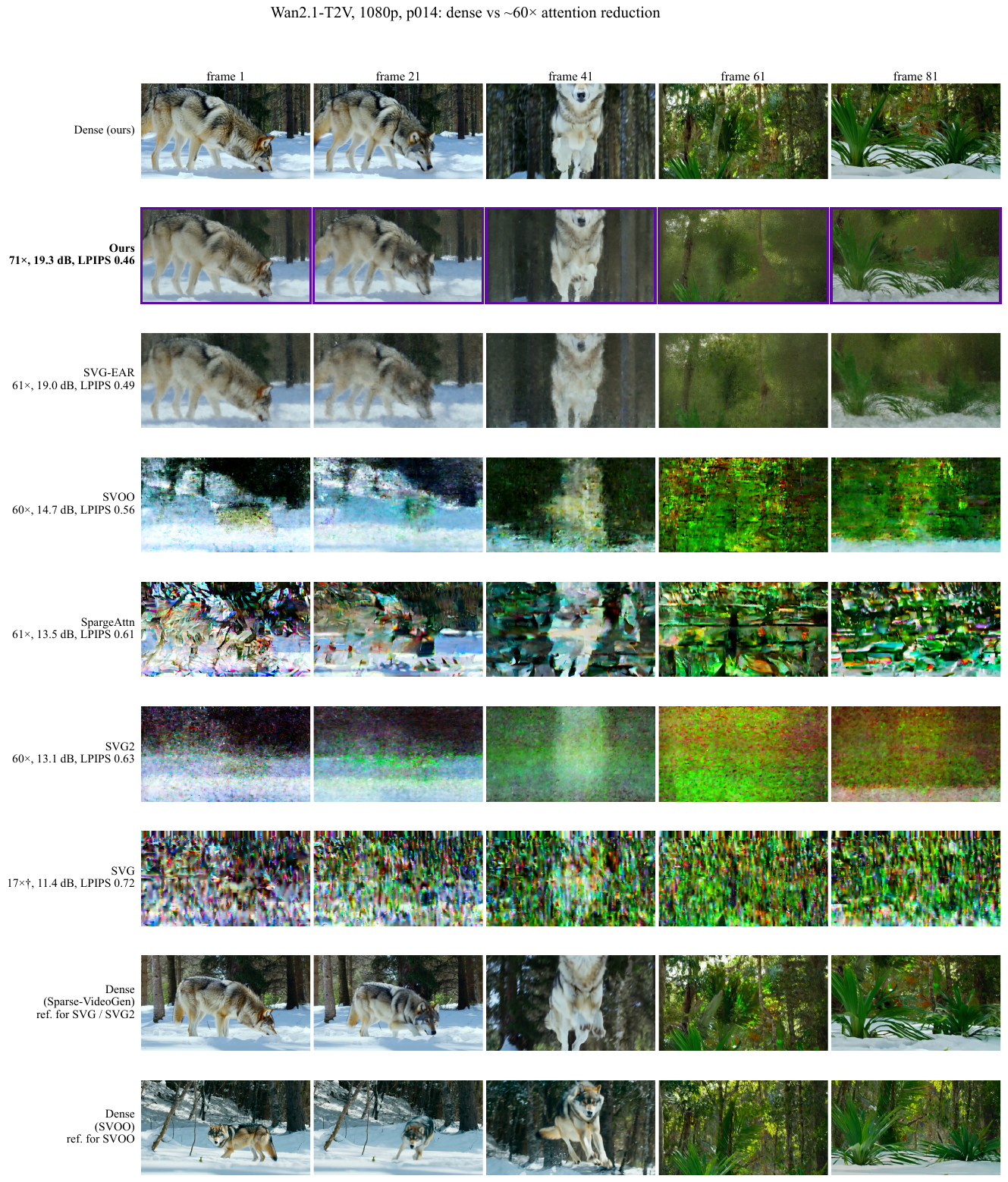}
    \caption{}
\end{figure*}

\begin{figure*}[t]
    \centering
    \includegraphics[width=\textwidth]{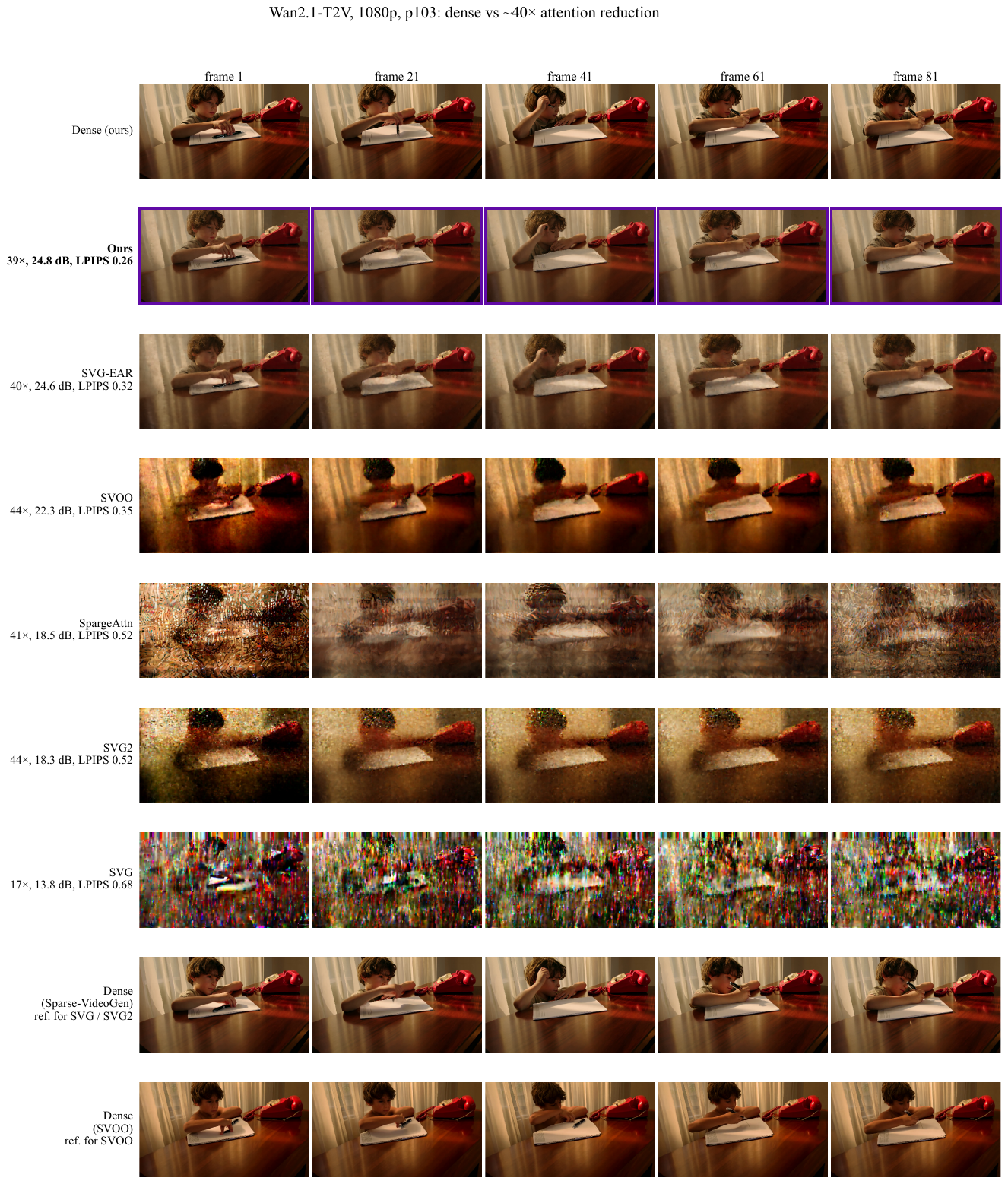}
    \caption{}
\end{figure*}



\end{document}